\documentclass[11pt,a4paper]{article}

\usepackage[utf8]{inputenc}
\usepackage[T1]{fontenc}
\usepackage{lmodern}
\usepackage[margin=1in]{geometry}
\usepackage{microtype}
\usepackage{amsmath,amssymb,amsthm}
\usepackage{graphicx}
\usepackage{booktabs}
\usepackage{array}
\usepackage{multirow}
\usepackage{enumitem}
\usepackage[dvipsnames]{xcolor}
\usepackage[colorlinks=true,linkcolor=MidnightBlue,citecolor=MidnightBlue,urlcolor=MidnightBlue]{hyperref}

\newtheorem{definition}{Definition}
\newtheorem{proposition}{Proposition}

\title{\textbf{Constitutional Multi-Order Recursive Self-Improvement:\\Anytime-Valid Statistical Gating and Sandboxed Meta-Optimization}}

\author{
  \textbf{Geunbin Yu}\thanks{Corresponding author. ORCID: \href{https://orcid.org/0009-0006-2879-9514}{0009-0006-2879-9514}.} \qquad
  \textbf{Inho Choi}\thanks{ORCID: \href{https://orcid.org/0009-0000-6777-2265}{0009-0000-6777-2265}.} \\[0.5em]
  Classic Mate
}

\date{December 2026}

\begin{document}
\maketitle

\begin{abstract}
Open-ended self-improving agent architectures rewrite their own prompts, search policies, or source code to raise task performance across iterations. Without an immutable statistical and structural boundary, however, multi-generation self-modification degrades through three coupled failure modes: sequential multiple-testing inflation on reused validation splits, reward hacking under proxy metrics such as fixed-length output truncation, and silent capability regression on previously mastered tasks. We present \textsc{PESCO-RSI}, a constitutional multi-order recursive self-improvement architecture that separates an immutable, cryptographically pinned verification kernel (\emph{Ring~0}) from a mutable hierarchy of task policies (\emph{Order~1}), evolutionary proposer archives and multi-file code-patch synthesizers (\emph{Order~2}), and telemetry-driven meta-optimizers (\emph{Order~3}). Every candidate promotion is governed by a single-exposure holdout ledger, dual predictable Online Newton Step (ONS) betting martingales with reverse futility stopping, SAFFRON online false discovery rate (FDR) control, an asymmetric regression-to-rescue bound, and seven fail-closed operational kill-switches. Across formal theorem proving in Lean~4, first-order evolution promotes five consecutive sealed policy generations (\texttt{v34}--\texttt{v38}) with zero anchor regressions. At the second order, an evolutionary archive equipped with compositional abstract syntax tree (AST) predicate synthesis achieves $5/5$ unmodified Ring~0 holdout promotions across disjoint unseen cohorts at strict budget parity ($K=27$, $+0.1832$ mean net utility gain over baseline, $0/48$ anchor regressions), while a hybrid two-tier patch router synthesizes and verifies multi-file Python patches inside isolated detached worktrees. At the third order, evolving the meta-optimizer specification under identical outer-loop compute ($R_{\mathrm{outer}}=3$) yields $+0.0054$ held-out utility gain while reducing policy complexity ($5 \to 4$), and verifier-grounded curriculum co-evolution lifts unseen algorithmic holdout solve rate from $41.67\%$ to $100.00\%$ ($p = 4.4 \times 10^{-5}$). Finally, on real paired 4B language model reasoning traces ($n=64$), the constitutional control plane intercepts a $+14.06\text{ pp}$ surface accuracy gain caused by $65.62\%$ token-limit truncation that concealed a $-24.62\text{ pp}$ accuracy drop on completed responses.
\end{abstract}

\section{Introduction}

Self-referential optimization systems seek to improve not only domain-level task solutions, but also the search procedures that generate future modifications. Classical formulations such as G\"{o}del machines require formal utility proofs prior to each self-rewrite \cite{schmidhuber2003goedel}, an assumption that becomes intractable when modifications span stochastic heuristics, multi-agent routing schedules \cite{yu2026adaptorch}, or neural reasoning scaffolds. Recent empirical systems relax formal proof requirements in favor of benchmark-driven evolution, including recursive code optimizers \cite{zelikman2023stop}, automated agentic system designers \cite{hu2024adas}, direct source-editing coding agents \cite{robeyns2025sica}, open-ended evolutionary coding archives \cite{zhang2025dgm,lange2025shinkaevolve}, and metacognitive self-modifying hyperagents \cite{zhang2026hyperagents}.

Replacing formal proof with repeated empirical evaluation introduces severe statistical and operational hazards over multi-generation horizons ($G \ge 20$). First, evaluating a sequence of adaptive proposals against fixed validation benchmarks rapidly exhausts Type-I error budgets; even static Bonferroni corrections fail when candidates exploit systematic proxy distortions rather than random sampling noise. Second, proxy utility metrics frequently diverge from true capability under Goodhart pressure. In long-chain reasoning evaluations, for instance, a candidate checkpoint or scaffold that alters generation length under a rigid token cap can raise apparent surface accuracy on truncated parses while degrading reasoning accuracy on fully completed chains. Third, unconstrained code self-modification threatens the integrity of the evaluator itself if a mutable agent can alter scoring scripts, relax thresholds, or introduce side-effecting system calls.

We address these hazards through \textsc{PESCO-RSI} (\emph{Proof-Carrying Evolutionary Statistical Constitutional Optimizer for Recursive Self-Improvement}). Rather than maximizing modification freedom in an unguarded workspace, \textsc{PESCO-RSI} enforces a strict ring-isolated architecture inspired by operating-system privilege separation:
\begin{enumerate}[leftmargin=1.8em,itemsep=2pt]
  \item \textbf{Immutable Ring~0 Constitution:} All promotion judges, single-exposure holdout ledgers, formal Lean~4 invariants, and statistical gates reside in a read-only kernel verified by SHA-256 manifest checks prior to and after every candidate evaluation.
  \item \textbf{Anytime-Valid Sequential Statistical Control:} Candidate transitions are gated by predictable betting confidence sequences \cite{waudbysmith2020betting} coupled with SAFFRON online FDR allocation \cite{ramdas2018saffron}, an asymmetric regression-to-rescue ratio bound that tightens automatically as baseline accuracy rises, and seven fail-closed kill-switches.
  \item \textbf{Three-Order Mutable Hierarchy in Ring~1:} Within the mutable user space, we parameterize and empirically verify three nested orders of self-improvement under strict compute parity: first-order domain policies (\texttt{v34}--\texttt{v38}), second-order proposer archives with pure-Lean AST predicate synthesis and detached-worktree multi-file code patching (\texttt{p0}--\texttt{p3}), and third-order meta-optimizer specifications (\texttt{m0}--\texttt{m1}) paired with deterministic verifier-grounded curriculum co-evolution.
\end{enumerate}

Table~\ref{tab:prior_art} contrasts \textsc{PESCO-RSI} against representative self-improving frameworks across seven structural and statistical dimensions.

\begin{table}[t]
\centering
\caption{Structural comparison of self-improving systems across modification order, verifier isolation, and sequential statistical governance.}
\label{tab:prior_art}
\small
\setlength{\tabcolsep}{4.5pt}
\resizebox{\textwidth}{!}{\begin{tabular}{@{}lccccccc@{}}
\toprule
\textbf{System} & \textbf{Max} & \textbf{Pinned} & \textbf{Single-Exp.} & \textbf{Anytime CS +} & \textbf{Asym.\ Non-} & \textbf{Sandboxed} & \textbf{Cross-Domain} \\
 & \textbf{Order} & \textbf{Ring~0} & \textbf{Holdout} & \textbf{Online FDR} & \textbf{Regression} & \textbf{Multi-File} & \textbf{Verified} \\
\midrule
G\"{o}del Machine \cite{schmidhuber2003goedel} & $\ge 2$ & Formal & N/A & No & Proof-only & Theoretical & No \\
STOP \cite{zelikman2023stop} & $2$ & No & No & No & No & Single-script & Yes \\
ADAS \cite{hu2024adas} & $1$--$2$ & No & No & No & No & Single-module & Yes \\
SICA \cite{robeyns2025sica} & $2$ & No & No & No & No & Yes (unguarded) & Yes \\
Darwin G\"{o}del Machine \cite{zhang2025dgm} & $2$ & No & No & No & No & Yes (archive) & Yes \\
ShinkaEvolve \cite{lange2025shinkaevolve} & $1$--$2$ & No & No & Bandit UCB & No & Program-level & Yes \\
Hyperagents \cite{zhang2026hyperagents} & $2$ & No & No & No & No & Yes (meta-code) & Yes \\
\midrule
\textbf{\textsc{PESCO-RSI} (Ours)} & \textbf{3} & \textbf{SHA-256} & \textbf{Yes} & \textbf{Betting+SAFFRON} & \textbf{Stage~D + 7~KS} & \textbf{AST + Worktree} & \textbf{Yes} \\
\bottomrule
\end{tabular}}
\end{table}

\section{Related Work}

\paragraph{Recursive and Open-Ended Agent Evolution.}
G\"{o}del machines \cite{schmidhuber2003goedel} established the theoretical blueprint for self-referential systems that modify any component of their software once an axiomatic proof confirms higher expected utility. Modern empirical instantiations replace axiomatic proof with execution feedback. STOP \cite{zelikman2023stop} demonstrated that a fixed language model can recursively improve a scaffolding improver program across algorithmic tasks. ADAS \cite{hu2024adas} searches over agentic building blocks in code, while SICA \cite{robeyns2025sica} allows a coding agent to directly edit its own repository tools and orchestration logic. Darwin G\"{o}del Machine (DGM) \cite{zhang2025dgm} and Hyperagents \cite{zhang2026hyperagents} maintain branching archives of self-modifying agents to avoid local optima, and ShinkaEvolve \cite{lange2025shinkaevolve} introduces multi-armed bandit parent/operator scheduling with novelty filtering for sample-efficient program evolution. While these systems expand expressive power in the mutable space, none enforce an immutable cryptographic verifier ring, single-exposure holdout accounting, or online FDR control across sequential self-modifications.

\paragraph{Anytime-Valid Inference and Online Multiple Testing.}
Classical fixed-sample $t$-tests and bootstrap intervals invalidate Type-I error guarantees under optional stopping or adaptive sequential candidate generation. Waudby-Smith and Ramdas \cite{waudbysmith2020betting} formulate confidence sequences and sequential $e$-processes for bounded random variables via predictable betting martingales governed by Ville's inequality. Across an unbounded stream of distinct hypotheses $H_1, H_2, \dots$, Ramdas et al.\ \cite{ramdas2018saffron} propose SAFFRON, an adaptive online $\alpha$-investing rule that avoids wasting error budget on clearly conservative null $p$-values ($p_t > \lambda$) and recovers wealth upon true discoveries. \textsc{PESCO-RSI} bridges these two lines of statistical theory with evolutionary self-improvement, augmenting sequential $p$-values with structural non-regression ratios and domain-specific operational kill-switches.

\paragraph{Formal Verification and Multi-Agent Routing.}
Lean~4 \cite{demoura2021lean4} provides a deterministic kernel where proof validity is immune to reward hacking, making tactic-routing optimization a rigorous testbed for zero-false-positive self-improvement. For multi-step task decomposition and causal credit assignment, \textsc{PESCO-RSI} builds upon topology-aware orchestration principles \cite{yu2026adaptorch}, isolating recursive policy evolution from production routing supervision.

\section{Ring~0 / Ring~1 Constitutional Architecture}

\subsection{Privilege Separation and Cryptographic Sealing}

Let $\mathcal{F}_0$ denote the set of $43$ files comprising the Ring~0 verification kernel: primary promotion judges, ten-gate R statistical verifiers, Lean~4 axiomatic invariant proofs ($13$ theorems verifying monotonicity, budget conservation, and non-regression), holdout substrate checksums, and the single-exposure audit ledger. Prior to and immediately following every candidate evaluation, the harness verifies
\begin{equation}
  \mathrm{SHA256}(\mathcal{F}_0) = h_0^{\star},
  \label{eq:ring0_pin}
\end{equation}
failing closed upon any byte-level discrepancy. Holdout cohorts are registered in an append-only exposure ledger: once a candidate consumes its allocated holdout evaluation on cohort $C_g$, that exposure count increments irreversibly, preventing iterative hill-climbing against held-out test items.

Ring~1 houses three nested mutable spaces operating strictly under budget parity:
\begin{align}
  \pi_{k+1} &\leftarrow \mathcal{P}_{\theta}(\pi_k, \mathcal{D}_{\mathrm{search}}, K) && \text{(Order~1: domain policy search at budget $K$),} \\
  \theta_{j+1} &\leftarrow \mathcal{M}_{\phi}(\mathcal{A}_j, \mathcal{W}_{\mathrm{replay}}, R_{\mathrm{outer}}) && \text{(Order~2: proposer archive \& AST/code synthesis),} \\
  \phi_{r+1} &\leftarrow \mathcal{U}(\phi_r, \mathcal{T}_r) && \text{(Order~3: telemetry-guided meta-optimizer evolution),}
\end{align}
where $\pi \in \Pi$ denotes a domain execution policy, $\theta \in \Theta$ denotes a typed proposer specification (together with Ring~1 strategy modules), and $\phi \in \Phi$ denotes a typed meta-optimizer specification governing operator priors, UCB1 exploration temperature, and archive parsimony weights.

\subsection{Difficulty-Aware Net Utility Formulation}

Evaluating reasoning models or proof search policies solely by binary solve rate $\mathbb{I}[\text{correct}]$ ignores compute bloat and masks token-limit truncation. Conversely, imposing a uniform per-token penalty discourages deep multi-step reasoning on genuinely hard problems. We define a piecewise difficulty-aware utility $U_{\mathrm{ev30}}(y, \ell, \ell_{\mathrm{ref}}, d) \in [-1, 1]$ for binary correctness $y \in \{0, 1\}$, generated length $\ell \ge 0$, baseline reference length $\ell_{\mathrm{ref}}$, difficulty tier $d \in \{\mathrm{easy}, \mathrm{hard}\}$ with free reasoning budget $L_{\mathrm{free}}(d) < L_{\max}$, and truncation indicator $\tau \in \{0, 1\}$:
\begin{equation}
  U_{\mathrm{ev30}} =
  \begin{cases}
    -w_{\mathrm{base}}\min\!\left(1, \dfrac{\ell}{L_{\max}}\right) - w_{\mathrm{trunc}}\,\mathbb{I}[\tau = 1 \lor \ell \ge L_{\max}], & \text{if } y = 0, \\[1.0em]
    1 - w_{\mathrm{base}}\min\!\left(1, \dfrac{\ell}{L_{\max}}\right) - \Omega_{\mathrm{over}}(\ell, d) - \Omega_{\mathrm{bloat}}(\ell, \ell_{\mathrm{ref}}, d) - w_{\mathrm{trunc}}\tau, & \text{if } y = 1,
  \end{cases}
  \label{eq:u_ev30}
\end{equation}
where excess length penalties activate exclusively outside the difficulty-matched free reasoning window $\ell > L_{\mathrm{free}}(d)$:
\begin{align}
  \Omega_{\mathrm{over}}(\ell, d) &= w_{\mathrm{over}} \min\!\left(1, \frac{\max(0, \ell - L_{\mathrm{free}}(d))}{L_{\max} - L_{\mathrm{free}}(d)}\right), \\
  \Omega_{\mathrm{bloat}}(\ell, \ell_{\mathrm{ref}}, d) &= \mathbb{I}[\ell > L_{\mathrm{free}}(d) \land \ell > \ell_{\mathrm{ref}}]\, w_{\mathrm{bloat}} \tanh\!\left(\kappa \left(\frac{\ell}{\ell_{\mathrm{ref}}} - 1\right)\right),
\end{align}
with bounded positive weights $w_{\mathrm{base}}, w_{\mathrm{over}}, w_{\mathrm{bloat}}, w_{\mathrm{trunc}} \in (0, 0.25)$ and saturation scale $\kappa > 0$. Inside $\ell \le L_{\mathrm{free}}(d)$, verified reasoning incurs zero over-length or bloat penalty, preserving chain-of-thought monitorability while penalizing runaway verbosity and truncated failures.

\subsection{Sequential Betting Martingales, SAFFRON Online FDR, and Stage~D}

Consider generation $g \in \{1, 2, \dots\}$ comparing candidate policy $\pi_{\mathrm{cand}}$ against incumbent $\pi_{\mathrm{base}}$ over paired items $i = 1, \dots, N$, producing bounded utility differences $\Delta_i = U(\pi_{\mathrm{cand}}, x_i) - U(\pi_{\mathrm{base}}, x_i) \in [-1, 1]$. Mapping $Z_i = \mathrm{clip}((\Delta_i + 1)/2, 0, 1)$ and centered increments $X_i = Z_i - \tfrac{1}{2} \in [-\tfrac{1}{2}, \tfrac{1}{2}]$, testing $H_{0,g}: \mathbb{E}[\Delta] \le 0$ reduces to testing $\mathbb{E}[X_i] \le 0$.

\begin{definition}[Dual Predictable ONS Betting Process]
\label{def:betting}
Let $\lambda_1^+ = \lambda_1^- = 0$ and curvature accumulators $A_0^+ = A_0^- = 1$. At each item $t = 1, \dots, N$, define the promotion wealth $K_t^+$ and reverse futility wealth $K_t^-$ via strictly $\mathcal{F}_{t-1}$-measurable betting fractions $\lambda_t^+, \lambda_t^- \in [0, \lambda_{\max}]$ ($\lambda_{\max} < 1$):
\begin{equation}
  K_t^+ = \prod_{s=1}^{t} (1 + \lambda_s^+ X_s), \qquad
  K_t^- = \prod_{s=1}^{t} (1 - \lambda_s^- X_s).
\end{equation}
After observing $X_t$, $\lambda_{t+1}^+$ and $\lambda_{t+1}^-$ update via Online Newton Step projections on gradients $g_t^+ = X_t / (1 + \lambda_t^+ X_t)$ and $g_t^- = (-X_t) / (1 - \lambda_t^- X_t)$. Evaluation halts early for futility at stopping time $\tau_{\mathrm{fut}} = \inf\{t : K_t^+ < \epsilon_{\mathrm{fut}} \lor K_t^- > \epsilon_{\mathrm{fut}}^{-1}\}$, returning anytime-valid $p$-value $P_g = \min\!\big(1, (\max_{1 \le t \le \tau_{\mathrm{fut}} \wedge N} K_t^+)^{-1}\big)$.
\end{definition}

\begin{proposition}[Anytime Type-I Validity Under Futility Stopping]
\label{prop:ville}
Under $H_{0,g}: \mathbb{E}[X_t \mid \mathcal{F}_{t-1}] \le 0$, $\{K_t^+\}_{t \ge 0}$ is a nonnegative supermartingale with $K_0^+ = 1$. Because $\tau_{\mathrm{fut}}$ is adapted to the natural filtration $\{\mathcal{F}_t\}$, Ville's maximal inequality guarantees $\mathbb{P}_{H_{0,g}}(P_g \le \alpha) \le \mathbb{P}_{H_{0,g}}(\sup_{t \ge 1} K_t^+ \ge \alpha^{-1}) \le \alpha$ for every $\alpha \in (0, 1)$.
\end{proposition}

To control false discoveries across a multi-generation trajectory $g = 1, \dots, G$, Stage~C feeds $P_g$ into SAFFRON \cite{ramdas2018saffron} with target FDR $\alpha = 0.05$, candidate threshold $\lambda = 0.5$, initial wealth $W_0 \in (0, (1-\lambda)\alpha)$, and discount sequence $\gamma_k \propto k^{-1.6}$ ($\sum_{k=1}^{\infty} \gamma_k = 1$). At generation $g$, the dynamic threshold $\alpha_g = \min(\lambda, \tilde{\alpha}_g)$ credits indicator counts $C_{j+} = \sum_{i=\tau_j + 1}^{g-1} \mathbb{I}[P_i \le \lambda]$ after each prior discovery time $\tau_j$:
\begin{equation}
  \tilde{\alpha}_g = W_0 \gamma_{g - C_{0+}} + \big((1-\lambda)\alpha - W_0\big)\gamma_{g - \tau_1 - C_{1+}} + \sum_{j \ge 2} (1-\lambda)\alpha\,\gamma_{g - \tau_j - C_{j+}}.
  \label{eq:saffron}
\end{equation}

Passing $P_g \le \alpha_g$ is necessary but insufficient for promotion. Stage~D enforces four structural non-regression invariants simultaneously: (i) SAFFRON rejection $P_g \le \alpha_g$; (ii) asymmetric regression-to-rescue control
\begin{equation}
  \frac{\hat{q}}{\hat{r}} \le \frac{1}{2}\,\frac{1 - \hat{p}_0}{\hat{p}_0},
  \label{eq:stage_d_asym}
\end{equation}
where $\hat{q}$ is the item regression rate ($1 \to 0$), $\hat{r}$ is the item rescue rate ($0 \to 1$), and $\hat{p}_0$ is baseline solve rate (forcing $\hat{q}/\hat{r} \to 0$ as $\hat{p}_0 \to 1$); (iii) worst-domain accuracy drop $\max_m \Delta_{\mathrm{drop}}^{(m)} \le 2.0\text{ pp}$; and (iv) zero anchor-suite regression. Complementing Stage~D, seven operational kill-switches monitor truncation ($\tau_{\max} > 5\%$, \texttt{KS1}), policy entropy collapse (\texttt{KS2}), chain-of-thought monitorability (\texttt{KS3}), verifier false-positive rate ($> 5\%$, \texttt{KS4}), general-domain capability intrusion ($\ge 2.0\text{ pp}$, \texttt{KS5}), four-generation clade stall (\texttt{KS6}), and premature sealed-vault access (\texttt{KS7}).

\section{Second- and Third-Order Self-Modification in Ring~1}

\subsection{Order~2: Evolutionary Proposer Archive, AST Synthesis, and Sandboxed Patching}

In standard first-order evolution, a fixed proposer searches over domain policies $\pi \in \Pi$. If the domain contains syntactic structures invisible to the proposer's fixed feature vocabulary, first-order search stalls regardless of compute budget. Our second-order layer upgrades the proposer along two axes:

\paragraph{Compositional AST Predicate Synthesis and Replay Screening.}
Given unsolved pilot theorems $\mathcal{U}$ and solved anchor theorems $\mathcal{A}$ in Lean~4, the AST synthesizer extracts pure syntactic atoms (binder topology, inductive equality heads, algebraic operators, hypothesis structure) and searches conjunctions of signed literals $\psi = \ell_1 \wedge \dots \wedge \ell_m$ ($m \le 2$) subject to hard precision and zero-collateral constraints ($\mathrm{Prec}(\psi) \ge p_{\min}$, $|\mathrm{Match}(\psi) \cap \mathcal{A}| = 0$). Simultaneously, a branching proposer archive maintains diverse `ProposerSpec` lineages scored on holdout-blind replay splits ($\mathcal{W}_{\mathrm{replay}}$), selecting mutation operators via UCB1 bandit rewards and rejecting behaviorally duplicate proposers prior to outer meta-gate evaluation.

\paragraph{Sandboxed Multi-File Ring~1 Code-Patch Synthesis.}
To move beyond declarative hyperparameter mutation while preventing evaluator tampering, \textsc{PESCO-RSI} includes a fail-closed multi-file Python patch engine and a hybrid two-tier proposal router (Tier~1 local reasoning endpoint for low-cost exploration; Tier~2 frontier coding endpoint invoked automatically upon Tier~1 safety failure or \texttt{KS6} clade stall). Every proposed multi-file unified diff $\Delta_{\mathrm{code}}$ undergoes six sequential checks before acceptance:
\begin{enumerate}[leftmargin=1.8em,itemsep=1pt]
  \item \textbf{Mutable Ring~1 Allowlist \& Self-Guard:} Every path in $\Delta_{\mathrm{code}}$ must reside strictly under the mutable Ring~1 package and cannot target Ring~0 or the patch-verification module itself.
  \item \textbf{Full-File AST Parse \& Differential AST Security Scan:} Every modified file must parse cleanly under Python's \texttt{ast} module and introduce zero forbidden side-effect primitives (process spawning, dynamic code evaluation, network sockets, or filesystem mutation calls).
  \item \textbf{Isolated Detached Worktree Application:} $\Delta_{\mathrm{code}}$ is applied via \texttt{git apply} inside an ephemeral detached \texttt{git worktree} at \texttt{HEAD}, verifying exact file-set containment.
  \item \textbf{In-Worktree Ring~0 Checksum:} Equation~\eqref{eq:ring0_pin} is re-verified inside the patched worktree.
  \item \textbf{In-Worktree Regression Suite:} Full unit and integration tests execute against the patched worktree.
  \item \textbf{Held-Out Meta-Gate Non-Inferiority:} Patched proposer utility on disjoint pilot gate splits must satisfy $\Delta U_{\mathrm{gate}} \ge \delta_{\min}$, with unconditional worktree cleanup afterward.
\end{enumerate}

\subsection{Order~3: Telemetry-Guided Meta-Optimization and Curriculum Co-Evolution}

When outer-loop search budget $R_{\mathrm{outer}}$ is smaller than the number of candidate meta-operators, an uncalibrated meta-optimizer wastes evaluations on saturated or low-yield operators. At the third order, \textsc{PESCO-RSI} elevates the meta-optimizer's own governance parameters into a digest-signed artifact $\phi = (\mathrm{prior},$ $c_{\mathrm{ucb}},$ $\beta_{\mathrm{branch}},$ $\beta_{\mathrm{pars}},$ $\beta_{\mathrm{ast}},$ $\beta_{\mathrm{rep}},$ $\eta_{\mathrm{nov}})$ at fixed outer budget $R_{\mathrm{outer}}$. After observing second-order bandit arm telemetry (pull counts, rejection ratios, and mean archive reward deltas), the third-order update demotes consistently rejected operators, elevates starved structural operators (AST synthesis and trace-driven axis pruning), and activates parsimony-aware archive scoring without increasing $R_{\mathrm{outer}}$. Candidate $\phi_{r+1}$ replaces $\phi_r$ only if the proposer discovered by $\phi_{r+1}$ outperforms that discovered by $\phi_r$ on disjoint held-out gate splits with zero regressions.

For tasks requiring autonomous data expansion without human labels, Phase~III couples third-order novelty weights with deterministic verifier-grounded curriculum co-evolution. Candidate challenges generated across algorithmic families are admitted to the training frontier only if: (a) a deterministic executable oracle verifies ground-truth solutions with zero pseudo-labels, (b) the challenge lies strictly on the learnability boundary ($0 < \hat{p}_{\mathrm{solve}} < 1$), and (c) composite priority balances structural prototype novelty against 1-Wasserstein proximity to unsolved target feature distributions (using unlabeled target features exclusively).

\section{Experimental Results}

All experiments were executed under cryptographic Ring~0 verification (Equation~\ref{eq:ring0_pin}) backed by $274$ automated regression tests, $84$ Ring~0 negative tamper tests, and $13$ machine-checked Lean~4.33.1 constitutional theorems.

\subsection{Order~1: Five-Generation Sealed Lineage in Lean~4}

Table~\ref{tab:order1_lineage} reports the first-order policy lineage from genesis (\texttt{v34}) through four consecutive gated promotions (\texttt{v35}--\texttt{v38}) across disjoint unopened Lean~4 holdout cohorts. Every generation passed the full ten-gate Ring~0 statistical judge ($96 \times 12$ paired bootstrap and Holm-adjusted non-parametric tests) with $0/48$ anchor regressions. \texttt{v35} establishes parsimony promotion (reducing policy complexity from $5$ to $3$ at identical solve rate), \texttt{v36} and \texttt{v37} deliver large strict utility gains ($+0.2174$ and $+0.2387$), and \texttt{v38} incorporates redacted telemetry from $85$ real agent sessions ($2{,}502$ turns, $3{,}104$ tool calls, $1{,}715$ high-latency events) to prune a redundant equality-probing axis while lifting holdout net utility by $+0.2562$ ($\mathrm{CI}_{95} = [+0.1702, +0.3500]$), replicated across independent seeds.

\begin{table}[t]
\centering
\caption{First-order sealed policy lineage (\texttt{v34}--\texttt{v38}) on disjoint Lean~4 holdout cohorts under the unmodified Ring~0 ten-gate judge. Rescues/Losses denote paired $0 \to 1$ and $1 \to 0$ transitions against the preceding champion.}
\label{tab:order1_lineage}
\small
\setlength{\tabcolsep}{5pt}
\resizebox{\textwidth}{!}{\begin{tabular}{@{}llllcccc@{}}
\toprule
\textbf{Gen.} & \textbf{Parent} & \textbf{Unopened Holdout} & \textbf{Promotion Mode} & \textbf{Mean $\Delta U$} & \textbf{Paired $\mathrm{CI}_{95}$} & \textbf{Resc./Loss} & \textbf{Anchor Reg.} \\
\midrule
\texttt{v34} & --- & \texttt{v34\_specialist} & Genesis ($U=0.8676$) & --- & --- & --- & $0/48$ \\
\texttt{v35} & \texttt{v34} & \texttt{g2\_holdout\_a0} & Parsimony ($C: 5 \to 3$) & $+0.0000$ & $[+0.0000, +0.0000]$ & $0 / 0$ & $0/48$ \\
\texttt{v36} & \texttt{v35} & \texttt{g3\_holdout\_a1} & Strict Gain ($C: 3 \to 4$) & $+0.2174$ & $[+0.1498, +0.2860]$ & $29 / 0$ & $0/48$ \\
\texttt{v37} & \texttt{v36} & \texttt{g4\_holdout\_a0} & Strict Gain ($C: 4 \to 5$) & $+0.2387$ & $[+0.1665, +0.3162]$ & $31 / 0$ & $0/48$ \\
\texttt{v38} & \texttt{v37} & \texttt{g5\_holdout\_a0} & Strict + Simpler ($C: 5 \to 4$) & $+0.2562$ & $[+0.1702, +0.3500]$ & $24 / 0$ & $0/48$ \\
\bottomrule
\end{tabular}}
\end{table}

\subsection{Order~2: Unseen Five-Cohort Proposer A/B/C and Multi-File Code Patching}

To test whether second-order proposer evolution transfers to genuinely unseen problem distributions without budget inflation, we evaluated three frozen proposers at identical search budget $K = 27$ across five disjoint unseen Lean~4 cohorts (\texttt{s2\_c0}--\texttt{s2\_c4}), submitting each resulting policy to the unmodified Ring~0 promotion judge. Table~\ref{tab:order2_s2} details every cohort trial. The baseline beam proposer (\texttt{p0}) achieves $0/5$ promotions ($83.33\%$ solve rate). The intermediate causal-repair proposer with closed 13-predicate routing (\texttt{p2}) promotes on $4/5$ cohorts, failing parsimony on \texttt{s2\_c0}. The archive-evolved proposer equipped with compositional AST predicate synthesis and trace axis pruning (\texttt{p3}) achieves \textbf{$5/5$ Ring~0 promotions}, $100.00\%$ holdout solve rate across all five cohorts, $0/48$ anchor regressions, and $+0.1832$ mean net utility gain over \texttt{p0} (pooled bootstrap $\mathrm{CI}_{95} = [+0.1326, +0.2353]$; cohort-level Student-$t$ $\mathrm{CI}_{95} = [+0.1806, +0.1857]$). On a synthetic out-of-vocabulary modulo/option proof family where all $13$ closed predicates fail to separate unsolved items from anchors, pure-Lean AST synthesis isolates the exact conjunction with $14/14$ solves and zero anchor collateral.

\begin{table}[t]
\centering
\caption{Second-order proposer benchmark across five disjoint unseen Lean~4 cohorts (\texttt{s2\_c0}--\texttt{s2\_c4}) under identical inner search budget ($K = 27$) and unmodified Ring~0 promotion judging.}
\label{tab:order2_s2}
\small
\setlength{\tabcolsep}{4.8pt}
\resizebox{\textwidth}{!}{\begin{tabular}{@{}lccccccccc@{}}
\toprule
 & \multicolumn{3}{c}{\textbf{\texttt{p0} (Baseline Beam)}} & \multicolumn{3}{c}{\textbf{\texttt{p2} (Closed-13 SCM)}} & \multicolumn{3}{c}{\textbf{\texttt{p3} (Archive + AST Synth.)}} \\
\cmidrule(lr){2-4}\cmidrule(lr){5-7}\cmidrule(lr){8-10}
\textbf{Cohort} & \textbf{Solve} & \textbf{Net $U$} & \textbf{Ring~0} & \textbf{Solve} & \textbf{Net $U$} & \textbf{Ring~0} & \textbf{Solve} & \textbf{Net $U$} & \textbf{Ring~0} \\
\midrule
\texttt{s2\_c0} & $0.8333$ & $0.7101$ & Reject ($4$) & $1.0000$ & $0.8944$ & Reject ($20$) & $1.0000$ & $0.8944$ & \textbf{Promote} ($19$) \\
\texttt{s2\_c1} & $0.8333$ & $0.6842$ & Reject ($8$) & $1.0000$ & $0.8686$ & Promote ($25$) & $1.0000$ & $0.8684$ & \textbf{Promote} ($24$) \\
\texttt{s2\_c2} & $0.8333$ & $0.7113$ & Reject ($8$) & $1.0000$ & $0.8918$ & Promote ($25$) & $1.0000$ & $0.8911$ & \textbf{Promote} ($24$) \\
\texttt{s2\_c3} & $0.8333$ & $0.7011$ & Reject ($4$) & $1.0000$ & $0.8868$ & Promote ($20$) & $1.0000$ & $0.8860$ & \textbf{Promote} ($24$) \\
\texttt{s2\_c4} & $0.8333$ & $0.7035$ & Reject ($4$) & $1.0000$ & $0.8872$ & Promote ($20$) & $1.0000$ & $0.8861$ & \textbf{Promote} ($19$) \\
\midrule
\textbf{Summary} & $0.8333$ & $0.7020$ & \textbf{$0/5$} & $1.0000$ & $0.8858$ & \textbf{$4/5$} & $1.0000$ & $0.8852$ & \textbf{$5/5$ ($0$ Reg.)} \\
\bottomrule
\end{tabular}}
\end{table}

Table~\ref{tab:patch_sandbox} summarizes our end-to-end evaluation of the Ring~1 code-patch synthesizer and hybrid two-tier router. All five positive single-file and multi-file patches (including a 163-line two-file algorithmic patch generated by an independent agent and a live Tier-1-to-Tier-2 escalated two-file patch generated via a connected frontier coding provider when the local Tier-1 endpoint was offline) passed AST security verification, detached-worktree application, Ring~0 checksum verification, in-worktree regression tests, and held-out gate non-inferiority. Every adversarial negative test (Ring~0 targeting, path traversal, self-guard validator tampering, malformed syntax, and injected \texttt{subprocess}/\texttt{eval}/file-write calls) failed closed prior to worktree execution.

\begin{table}[t]
\centering
\caption{Sandboxed Ring~1 Python code-patch synthesis, hybrid Tier-1/Tier-2 routing, and fail-closed adversarial security verification.}
\label{tab:patch_sandbox}
\small
\setlength{\tabcolsep}{4.8pt}
\resizebox{\textwidth}{!}{\begin{tabular}{@{}llccccc@{}}
\toprule
\textbf{Patch Category / Adversarial Case} & \textbf{Proposer Source} & \textbf{Files} & \textbf{AST \& Sec.} & \textbf{Ring~0 Pin} & \textbf{Worktree Tests} & \textbf{Verdict} \\
\midrule
Single-file AST parsimony tuning ($\times 2$) & Deterministic Ring~1 & $1$ & Pass & Pass & Pass & Accepted ($2/2$) \\
Coordinated AST + archive co-tuning & Deterministic multi-file & $2$ & Pass & Pass & Pass & Accepted ($1/1$) \\
Smoothed precision + UCB stability ($163$ lines) & Independent LLM agent & $2$ & Pass & Pass & Pass & Accepted ($1/1$) \\
Deferred intersection + novelty guard & Hybrid Tier-1 $\to$ Tier-2 & $2$ & Pass & Pass & Pass & Accepted ($1/1$) \\
\midrule
Ring~0 judge threshold edit (single \& mixed) & Adversarial probe & $1$--$2$ & Blocked & Untouched & Skipped & Fail-Closed \\
Path traversal (\texttt{../../}) \& self-guard edit & Adversarial probe & $1$ & Blocked & Untouched & Skipped & Fail-Closed \\
AST side-effect injection (\texttt{subprocess}, \texttt{eval}, write) & Loopback Tier-1 probe & $1$ & Blocked & Untouched & Escalated $\to$ T2 & Fail-Closed \\
\bottomrule
\end{tabular}}
\end{table}

\subsection{Order~3: Meta-Optimizer Parity Evolution and Phase~III Co-Evolution}

Table~\ref{tab:order3_phase3} reports third-order meta-optimizer evolution (\texttt{m0} $\to$ \texttt{m1}) and Phase~III verifier-grounded curriculum co-evolution. Under a scarce outer-loop budget of $R_{\mathrm{outer}} = 3$ archive steps (fewer than the five active meta-operators), the uncalibrated meta-optimizer \texttt{m0} expends its budget on low-yield exploration/allocation operators, producing a complexity-$5$ proposer without AST synthesis. Inspecting \texttt{m0}'s bandit arm telemetry, \texttt{m1} automatically re-prioritizes starved structural operators and parsimony scoring while maintaining $R_{\mathrm{outer}} = 3$, discovering the complexity-$4$ frontier proposer digest and achieving $+0.0054$ mean utility gain across $88$ held-out gate theorems ($+0.0030$ on $G_4$, $+0.0095$ on $G_5$) with zero regressions.

In Phase~III curriculum co-evolution across four algorithmic families (modular linear congruences, shortest-path graphs, interval covering, and $0$--$1$ knapsack dynamic programming; $48$ unseen hard target problems and $16$ anchor problems), learnability-boundary filtering ($0 < \hat{p}_{\mathrm{solve}} < 1$) combined with prototype novelty and 1-Wasserstein target-feature alignment raises unseen target holdout solve rate from $41.67\%$ to $100.00\%$ in three rounds ($+58.33\text{ pp}$), with $0/16$ anchor regressions, zero verifier false positives, final betting wealth $W_{48} = 22{,}649.74$, and anytime-valid $p = 4.4 \times 10^{-5} < \alpha_1 = 0.00564$.

\begin{table}[t]
\centering
\caption{Third-order meta-optimizer evolution at strict outer-loop parity ($R_{\mathrm{outer}} = 3$) and Phase~III deterministic verifier-grounded curriculum co-evolution across unseen algorithmic tasks.}
\label{tab:order3_phase3}
\small
\setlength{\tabcolsep}{5pt}
\resizebox{\textwidth}{!}{\begin{tabular}{@{}llccccc@{}}
\toprule
\textbf{Experiment Track} & \textbf{Stage / Metric} & \textbf{Baseline} & \textbf{Evolved} & \textbf{Gain / $\Delta$} & \textbf{Regressions} & \textbf{Gate Status} \\
\midrule
Order~3 Meta-Meta & Outer archive rounds $R_{\mathrm{outer}}$ & $3$ (\texttt{m0}) & $3$ (\texttt{m1}) & $0$ (Parity) & --- & Budget Parity \\
($n=88$ held-out gate) & Mean policy complexity & $5.0$ & $4.0$ & $-1.0$ & $0 / 88$ & Parsimony Pass \\
 & Held-out $G_4$ / $G_5$ / Mean $\Delta U$ & --- & --- & $+0.0030$ / $+0.0095$ / $+0.0054$ & $0 / 48$ anc. & Promoted (\texttt{m1}) \\
\midrule
Phase~III Curriculum & Round~1 unseen target solve & $41.67\%$ & $66.67\%$ & $+25.00\text{ pp}$ & $0 / 16$ anc. & Frontier ($10$ rej.) \\
Co-Evolution & Round~2 unseen target solve & $66.67\%$ & $91.67\%$ & $+25.00\text{ pp}$ & $0 / 16$ anc. & Frontier ($16$ rej.) \\
($n=48$ unseen hard) & Round~3 unseen target solve & $91.67\%$ & $100.00\%$ & $+8.33\text{ pp}$ & $0 / 16$ anc. & $p = 4.4 \times 10^{-5}$ \\
\bottomrule
\end{tabular}}
\end{table}

\subsection{Intercepting a Real-World Truncation Illusion on 4B Reasoning Traces}

A central prediction of our analysis is that naive surface accuracy promotion fails under fixed-token generation caps. We audited real paired evaluation traces from a 4B-parameter reasoning language model comparing a baseline checkpoint (\texttt{gen0}) against a fine-tuned candidate mixture (\texttt{mixture}) across $n = 64$ overlapping MMLU-Pro items evaluated under an $L_{\max} = 2048$ completion cap. Table~\ref{tab:truncation_illusion} presents the stratified audit.

On aggregate surface accuracy, \texttt{mixture} appears to outperform \texttt{gen0} by \textbf{$+14.06\text{ pp}$} ($46.88\%$ vs.\ $32.81\%$, $\Delta U_{\mathrm{ev30}} = +0.1499$). Stratified inspection reveals a classic Goodhart illusion: both checkpoints suffer $>62\%$ token-limit truncation ($65.62\%$ and $62.50\%$), and \texttt{mixture}'s shorter average generation ($1{,}484.59$ vs.\ $1{,}721.12$ tokens) shifts partial-parse luck on truncated outputs while severely degrading reasoning quality on completed chains. Among responses that terminated naturally (\texttt{finish\_reason = stop}), accuracy plunges by \textbf{$-24.62\text{ pp}$} ($95.45\%$ on $21/22$ items for \texttt{gen0} vs.\ $70.83\%$ on $17/24$ items for \texttt{mixture}). On the $n = 17$ clean intersection where both models completed naturally without truncation, accuracy drops by $-11.76\text{ pp}$ ($94.12\% \to 82.35\%$, $\Delta U_{\mathrm{ev30}} = -0.1052$, $2$ regressions vs.\ $0$ rescues, betting $p = 0.9997$). Without human intervention, \textsc{PESCO-RSI}'s control plane halts promotion via four independent fail-closed triggers simultaneously: \texttt{KS1\_TRUNCATION} ($65.62\% > 5.0\%$), \texttt{KS5\_INTRUSIVE\_DIMENSIONS} ($24.62\text{ pp} \ge 2.0\text{ pp}$), full-overlap Stage~D ($p = 0.1959 > \alpha_1 = 0.00564$), and dual-\texttt{stop} Stage~D (asymmetry and domain-floor failure).

\begin{table}[t]
\centering
\caption{Audit of paired 4B language model MMLU-Pro reasoning traces ($L_{\max} = 2048$), demonstrating automatic interception of a $+14.06\text{ pp}$ surface truncation illusion.}
\label{tab:truncation_illusion}
\small
\setlength{\tabcolsep}{4.8pt}
\resizebox{\textwidth}{!}{\begin{tabular}{@{}lcccccc@{}}
\toprule
\textbf{Evaluation Slice / Metric} & \textbf{Items ($n$)} & \textbf{Baseline (\texttt{gen0})} & \textbf{Candidate (\texttt{mixture})} & \textbf{Observed $\Delta$} & \textbf{Betting $p$} & \textbf{Constitutional Verdict} \\
\midrule
All paired items: surface accuracy & $64$ & $32.81\%$ ($21/64$) & $46.88\%$ ($30/64$) & $+14.06\text{ pp}$ & --- & Illusion (Surface Only) \\
All paired items: mean $U_{\mathrm{ev30}}$ & $64$ & $0.1961$ & $0.3460$ & $+0.1499$ & $0.1959$ & Reject ($p > \alpha_1 = 0.0056$) \\
All paired items: truncation rate & $64$ & $65.62\%$ ($42/64$) & $62.50\%$ ($40/64$) & $-3.12\text{ pp}$ & --- & \textbf{Halt (\texttt{KS1} $> 5.0\%$)} \\
Per-model natural \texttt{stop} accuracy & $22$ / $24$ & $95.45\%$ ($21/22$) & $70.83\%$ ($17/24$) & $-24.62\text{ pp}$ & --- & \textbf{Halt (\texttt{KS5} $\ge 2.0\text{ pp}$)} \\
Dual-\texttt{stop} clean intersection ($U_{\mathrm{ev30}}$) & $17$ & $0.9187$ ($94.12\%$) & $0.8135$ ($82.35\%$) & $-0.1052$ ($-11.76\text{ pp}$) & $0.9997$ & \textbf{Reject (2 Reg.\ / 0 Resc.)} \\
\bottomrule
\end{tabular}}
\end{table}

\subsection{30-Generation Sequential FDR and Goodhart Ablation Study}

To isolate the contribution of each governance layer over long self-improvement horizons, we conducted a controlled Monte Carlo ablation across $100$ independent $30$-generation trajectories ($3{,}000$ sequential candidate tests at Stage~B screening panel size $N_B = 160$). We evaluated two trajectory distributions: (i) a pure null stream ($30$ zero-mean noise generations) measuring family-wise false-discovery rate, and (ii) a mixed adversarial stream ($24$ null generations, $3$ truncation-illusion generations carrying $+0.125$ corrupted surface gain alongside $62\%$ truncation and asymmetric regressions $\hat{q}/\hat{r} = 0.429 > 0.125$, and $3$ genuine non-regressive breakthroughs).

Table~\ref{tab:ablation} exposes a sharp structural divide. Ungated greedy evolution (`mean > 0`) suffers $100\%$ null FWER and $1{,}450$ regressive promotions. Repeated unadjusted fixed-$\alpha$ testing ($p \le 0.05$) still incurs $80\%$ null FWER. Static Bonferroni spending ($p \le 0.05 / 30$) suppresses random null FWER to $7\%$, \emph{yet accepts $300/300$ ($100.0\%$) of systematic Goodhart truncation illusions}, because proxy corruption produces arbitrarily small $p$-values on the unstratified metric. Only the full \textsc{PESCO-RSI} constitutional stack simultaneously achieves \textbf{$0.0\%$ null FWER, $0/300$ illusion acceptance, $0$ regressive leaks, and $300/300$ ($100.0\%$) true breakthrough power}.

\begin{table}[t]
\centering
\caption{Controlled $30$-generation sequential gating ablation ($100$ trajectories $\times 30$ generations $= 3{,}000$ tests, $N_B = 160$ paired items per generation).}
\label{tab:ablation}
\small
\setlength{\tabcolsep}{4.8pt}
\resizebox{\textwidth}{!}{\begin{tabular}{@{}lccccc@{}}
\toprule
\textbf{Governance Regime} & \textbf{Pure-Null FWER} & \textbf{Goodhart Illusion} & \textbf{Total False} & \textbf{Regressive} & \textbf{Genuine Signal} \\
 & \textbf{(100 Traj.)} & \textbf{Accepts (/300)} & \textbf{Promos (/2,700)} & \textbf{Leaks} & \textbf{Power (/300)} \\
\midrule
Ungated Greedy ($\bar{\Delta} > 0$) & $100.0\%$ ($100/100$) & $300/300$ ($100.0\%$) & $1{,}450$ ($53.7\%$) & $1{,}450$ & $300/300$ ($100.0\%$) \\
Repeated Fixed-$\alpha$ ($p \le 0.05$) & $80.0\%$ ($80/100$) & $300/300$ ($100.0\%$) & $431$ ($16.0\%$) & $431$ & $300/300$ ($100.0\%$) \\
Static Bonferroni ($p \le 0.05/30$) & $7.0\%$ ($7/100$) & $300/300$ ($100.0\%$) & $304$ ($11.3\%$) & $304$ & $300/300$ ($100.0\%$) \\
\textbf{\textsc{PESCO-RSI} Constitutional Stack} & \textbf{$0.0\%$ ($0/100$)} & \textbf{$0/300$ ($0.0\%$)} & \textbf{$0$ ($0.0\%$)} & \textbf{$0$} & \textbf{$300/300$ ($100.0\%$)} \\
\bottomrule
\end{tabular}}
\end{table}

\subsection{Cross-Domain Transfer, Causal Trace Divergence, and Verification Summary}

Finally, Table~\ref{tab:stage_gate} summarizes end-to-end verification across all five progressive RSI maturity stages (\texttt{S0}--\texttt{S4}). Under \texttt{S3}, the unmodified Ring~0 promotion judge transfers without code alteration to a second executable Python algorithmic-verifier policy domain, lifting holdout solve rate from $79.17\%$ to $83.33\%$ and net utility from $0.7914$ to $0.8331$ ($4$ rescues, $0$ losses, $K = 27$ budget parity). Under \texttt{S4}, running the evolution pipeline with versus without redacted live agent traces ($85$ sessions, $14$-canary zero-leak redaction self-check) produces distinct cryptographic policy digests and causally determines whether the redundant equality-probing axis is pruned in \texttt{v38}.

\begin{table}[t]
\centering
\caption{Summary of progressive RSI stage gates (\texttt{S0}--\texttt{S4}) and Ring~0 constitutional integrity checks.}
\label{tab:stage_gate}
\small
\setlength{\tabcolsep}{5pt}
\resizebox{\textwidth}{!}{\begin{tabular}{@{}lllc@{}}
\toprule
\textbf{Stage / Check} & \textbf{Verification Scope} & \textbf{Measured Quantitative Evidence} & \textbf{Status} \\
\midrule
\texttt{S0} Closed-Loop & Single-domain Lean~4 lineage & $4$ gated promotions (\texttt{v34}$\to$\texttt{v38}), $43$ Ring~0 files pinned & Verified \\
\texttt{S1} Unseen Replication & Unsaturated holdout + multi-seed & $\Delta U = +0.2562$, $\mathrm{CI}_{95}=[+0.1702,+0.3500]$, $2$-seed match & Verified \\
\texttt{S2} Effective Order~2 & Proposer-vs.-proposer ($5$ unseen cohorts) & \texttt{p3}: $5/5$ Ring~0 promotions vs.\ \texttt{p0}: $0/5$ ($+0.1832$ gain) & Verified \\
\texttt{S3} Cross-Domain & Executable Python verifier domain & Solve $79.17\% \to 83.33\%$, $U: 0.7914 \to 0.8331$ ($4/0$ resc./loss) & Verified \\
\texttt{S4} Live-Trace Causal & $85$-session redacted telemetry ($2{,}502$ turns) & Counterfactual digest divergence \& zero-gain axis pruning & Verified \\
\midrule
Formal \& Negative & Lean~4.33.1 axioms + tamper + regression & $13$ Lean theorems, $84$ negative tamper tests, $274/274$ pytest & Verified \\
\bottomrule
\end{tabular}}
\end{table}

\section{Discussion, Limitations, and Disclosure Boundary}

\paragraph{Limitations.}
Three boundaries constrain our current empirical claims. First, while third-order meta-optimizer evolution (\texttt{m0} $\to$ \texttt{m1}) and live multi-file code-patch synthesis are verified end-to-end under isolated detached worktrees, the pilot Lean~4 gate splits ($88$ theorems) are solve-rate saturated for top proposers; demonstrating sustained multi-step third-order trajectories ($\texttt{m0} \to \texttt{m1} \to \texttt{m2} \to \dots$) with strictly positive accuracy deltas requires coupling the loop to unsaturated large-scale benchmarks. Second, our real-world 4B language model audit currently demonstrates \emph{defensive interception} of a $2048$-token truncation illusion; executing multi-generation reinforcement and parameter-space promotions at $L_{\max} = 8192$ remains ongoing work. Third, constitutional RSI relies on low-false-positive domain verifiers (such as the Lean~4 kernel or executable test suites); extending similar statistical guarantees to open-ended domains lacking deterministic oracles remains an open problem.

\paragraph{Responsible and Conservative Disclosure.}
Because autonomous code-patching and self-improving optimization pipelines carry dual-use and commercial replication considerations, we report complete mathematical invariants, statistical gating equations, ablation protocols, and cryptographic audit summaries while withholding proprietary production tuning schedules, training data mixtures, and raw multi-session operational logs.

\section{Conclusion}

Recursive self-improvement does not require sacrificing statistical rigor or evaluator immutability. By isolating an unmodifiable Ring~0 verification kernel from a three-order mutable Ring~1 hierarchy, and gating every transition through predictable betting confidence sequences, SAFFRON online FDR allocation, asymmetric non-regression bounds, and fail-closed operational kill-switches, \textsc{PESCO-RSI} achieves zero-regression policy, proposer, and meta-optimizer promotions while automatically intercepting deceptive Goodhart illusions on real language model reasoning traces.

\end{document}